\documentclass[conference]{IEEEtran}
\IEEEoverridecommandlockouts

\usepackage{amsmath,amssymb,amsfonts}
\usepackage{algorithmic}
\usepackage{graphicx}
\usepackage{textcomp}
\usepackage{xcolor}
\usepackage{booktabs}
\usepackage{adjustbox}
\usepackage[output-decimal-marker={.}]{siunitx}
\usepackage{needspace}
\usepackage[switch]{lineno}

\def\BibTeX{{\rm B\kern-.05em{\sc i\kern-.025em b}\kern-.08em
    T\kern-.1667em\lower.7ex\hbox{E}\kern-.125emX}}

\usepackage[backend=bibtex,style=numeric-comp,doi=true,sorting=none]{biblatex}
\usepackage[hidelinks]{hyperref}
\hypersetup{
    pdftitle={Robustness of RGB-T Pedestrian Detection Under Controlled Visible-Branch Degradation},
    pdfauthor={Enes Karacaoglan},
    pdfkeywords={RGB-T pedestrian detection, low-light vision, multimodal fusion, robustness, visible-branch degradation}
}
    
\begin{document}
\modulolinenumbers[1]

\title{Robustness of RGB-T Pedestrian Detection Under Controlled Visible-Branch Degradation\\
}

\author{
    \IEEEauthorblockN{1\textsuperscript{st} Enes Karacaoglan}
    \IEEEauthorblockA{
        \textit{Karlsruhe Institute of Technology} \\
        Karlsruhe, Germany \\
    }
    \and
    \IEEEauthorblockN{2\textsuperscript{nd} Hamza A. A. Gardi}
    \IEEEauthorblockA{
        \textit{Karlsruhe Institute of Technology} \\
        \textit{Institute of Industrial Information Technology} \\
        Karlsruhe, Germany \\
    }
}

\maketitle

\begin{abstract}
Pedestrian detection in low-light scenes is vulnerable to degradations of the visible image, including sensor noise, blur, reduced contrast, and partial sensor failure. 
RGB-thermal detection can mitigate this problem because thermal imagery remains informative when visible evidence becomes unreliable. 
This paper investigates how robust RGB-T pedestrian detection remains when only the visible branch is progressively degraded. 
A controlled robustness study is conducted on the LLVIP dataset using TFDet with a YOLOv5 detection backbone. 
RGB-only, thermal-only, and RGB-T detectors are compared under clean training, shared visible-branch robust training, and RGB-T-specific blackout-aware training. 
The degradation protocol includes low-light sensor noise, motion and defocus blur, haze-like contrast veiling, and structured visible-branch blackout while preserving image geometry, annotations, and RGB-thermal alignment. 
The results show that RGB-only detection degrades strongly under severe visible corruptions, whereas RGB-T models retain nearly all clean-domain performance. 
Shared robust training substantially improves RGB-only robustness, increasing mean corrupted mAP at IoU 0.5 by 0.154, but provides only marginal gains for RGB-T fusion because the thermal modality already acts as a strong robustness anchor.
Blackout-aware training mainly improves the stricter localization metric. 
These findings suggest that, in LLVIP-like low-light settings, modality complementarity is the dominant source of robustness, while corruption-aware training is most valuable when RGB is the only sensing modality.
\end{abstract}

\begin{IEEEkeywords}
RGB-T pedestrian detection, low-light vision, multimodal fusion, robustness, visible-branch degradation
\end{IEEEkeywords}

\section{Introduction}\label{sec:introduction}
Pedestrian detection in low-light environments remains a challenging problem for visual perception systems.
In safety-relevant applications such as surveillance, traffic monitoring, and autonomous perception, a missed pedestrian can have serious consequences.
At the same time, visible-light cameras are highly sensitive to illumination conditions.
At night or in poorly lit scenes, RGB images often suffer from low contrast, sensor noise, blur, and reduced object visibility.
A detector that performs well on clean images may therefore become unreliable when the visible image quality degrades.

RGB-thermal pedestrian detection offers a promising way to address this limitation.
While the RGB modality provides texture, color, and scene context, the thermal modality captures heat signatures that are largely independent of visible illumination.
This complementarity is particularly valuable in low-light scenes, where pedestrians may be difficult to distinguish in RGB images but remain visible in the infrared domain.

Datasets such as LLVIP make this problem experimentally accessible by providing aligned visible-infrared image pairs for low-light pedestrian detection \cite{jia_llvip_2021}.
Modern RGB-T fusion models, including TFDet, exploit such paired data to combine information from both modalities and improve pedestrian detection performance \cite{zhang_tfdet_2023}.

However, strong performance on a standard validation split does not necessarily imply robust behavior under degraded input conditions.
In real deployments, the visible branch may become unreliable in several ways because the image may become noisy, pedestrian contours may be blurred, contrast may be reduced by haze-like effects, or parts of the visible image may be unavailable because of sensor failure or partial occlusion.

For an RGB-only detector, such degradations directly reduce the available information.
For an RGB-T fusion detector, the situation is different, as the thermal branch may compensate for corrupted visible input.
However, the fusion model may still be disturbed by degraded RGB features.
This raises an important question: How robust is RGB-T pedestrian detection when the visible modality becomes progressively unreliable?

This paper investigates this question through a controlled robustness study on the LLVIP dataset.
The study uses TFDet with a YOLOv5 detection backbone as the RGB-T fusion model and compares it against single-modality RGB-only and thermal-only baselines.
In addition to clean training, robust training variants are created by applying stochastic visible-branch degradations during training.
The degradation protocol includes low-light sensor noise, motion and defocus blur, haze-like contrast veiling, and partial visible-branch blackout.
During evaluation, the RGB branch is corrupted across fixed severity levels, while the thermal branch remains unchanged.

This setup analyzes whether RGB-T fusion degrades more gracefully than RGB-only detection and whether robust training improves performance under corrupted visible input.
The paper focuses on the robustness behavior of RGB-only and RGB-T pedestrian detection models under practically motivated visible-branch degradations.

The main contributions of this work are:

\begin{itemize}
    \item A controlled visible-branch degradation protocol for low-light RGB-T pedestrian detection that preserves image geometry, bounding-box annotations, and RGB-thermal alignment.
    \item A comparison of clean and robustly trained RGB-only and RGB-T models under multiple degradation families and severity levels.
    \item A separate analysis of a fusion-specific blackout condition that simulates partial visible-modality failure.
    \item An empirical evaluation of whether RGB-T fusion and visible-branch robust training improve pedestrian detection robustness when RGB information becomes unreliable.
\end{itemize}

The remainder of this paper is structured as follows.
Section~\ref{sec:related_works} reviews related work in the domain of RGB-T pedestrian detection, low-light visible-infrared datasets, and robustness evaluation under common corruptions.
Section~\ref{sec:dataset_and_baselines} introduces the LLVIP dataset and the baseline models used in this study.
Section~\ref{sec:method_visible_degradation} describes the visible-branch degradation protocol and robust training setup.
Section~\ref{sec:experiments_and_results} presents the experimental protocol and reports the robustness results.
Section~\ref{sec:discussion} discusses the findings and limitations, and Section~\ref{sec:conclusion_and_outlook} concludes the paper.

\section{Related Work}\label{sec:related_works}

\subsection{RGB-T Pedestrian Detection}
\label{subsec:RGB-T_Pedestrian_Detection}

RGB-T pedestrian detection combines visible and thermal images to improve detection under difficult illumination conditions.
The KAIST multispectral pedestrian benchmark established aligned visible-thermal pedestrian detection as a standard research problem and showed the practical value of thermal information in dark environments \cite{hwang_multispectral_2015}.

LLVIP extends this setting to low-light visible-infrared vision and provides strictly aligned visible and infrared image pairs with pedestrian annotations, making it well suited for studying pedestrian detection when the RGB modality is weak \cite{jia_llvip_2021}.

Because this paper evaluates robustness on LLVIP, the dataset is not only a benchmark but also part of the motivation, as the visible images are already difficult, while the infrared modality still provides reliable pedestrian evidence.

A central problem in RGB-T detection is how the two modalities should be fused.
Li et al. showed that the usefulness of color and thermal information depends on illumination and proposed an illumination-aware Faster R-CNN that adaptively merges both modalities according to the estimated lighting condition \cite{li_illumination-aware_2018}.

Later work studied modality imbalance more explicitly.
Zhou et al. argued that multispectral pedestrian detection can suffer when the two modalities contribute unequally and proposed MBNet to improve modality-aware fusion and feature alignment \cite{zhou_improving_2020}.

MS-DETR further identified misalignment and modality imbalance as key challenges in multispectral pedestrian detection and addressed them with loosely coupled fusion and modality-balanced optimization \cite{xing_ms-detr_2023}.

The fusion model used in this paper is TFDet, which introduces target-aware fusion to enhance pedestrian-related fused features and suppress noisy background responses \cite{zhang_tfdet_2023}.

Unlike these works, this study does not propose a new fusion architecture.
Instead, it uses a TFDet-based detector to analyze how RGB-only, thermal-only, and RGB-T models behave when the visible branch is systematically degraded.

\subsection{Corruption Robustness and Low-Light Visible Degradation}
\label{subsec:corruption_robustness_and_low_light_visible_degradation}

Clean benchmark performance alone does not show whether a detector remains reliable under deployment-relevant image degradations.
Hendrycks and Dietterich introduced ImageNet-C to evaluate robustness under common corruptions such as noise, blur, weather effects, and digital distortions across multiple severity levels \cite{hendrycks_benchmarking_2019}.

Michaelis et al. transferred this idea to object detection and showed that detectors can suffer severe performance drops when image quality is degraded, even under non-adversarial corruptions \cite{michaelis_benchmarking_2019}.

These works motivate the evaluation protocol used in this paper.
Performance is measured not only on clean LLVIP images, but also under controlled visible-branch corruptions with fixed severity levels.

The specific corruption families used here are chosen for the low-light RGB-T setting.
In low-light imaging, noise and blur are particularly important because limited illumination creates a trade-off between signal-to-noise ratio and exposure time, which can increase sensor noise or motion blur \cite{salberg_effect_2009}.
Fog or haze-like veiling is included as a contrast-degrading visible corruption, while structured blackout simulates partial loss of visible information.

Robust training in this paper follows the broader idea that exposure to diverse degradations during training can improve corrupted-domain performance.
AugMix demonstrated this principle for image classification by using stochastic image transformations to improve robustness under distribution shift \cite{hendrycks_augmix_2019}.
The present work adapts this idea to pedestrian detection by applying domain-specific corruptions only to the visible branch while preserving image geometry, annotations, and RGB-thermal alignment.

\subsection{Degraded Modalities and Modality Imbalance in RGB-T Fusion}
\label{subsec:degraded_modalities_and_modality_imbalance_in_RGB-T_fusion}

Robustness in RGB-T detection is not only a question of image quality, but also a question of modality reliability.
If the visible branch becomes noisy, blurred, contrast-veiled, or partially unavailable, an RGB-T detector should ideally reduce its dependence on unreliable visible features and rely more strongly on thermal evidence.
Recent RGB-T work has started to study this problem directly.

Rathinam et al. investigated RGB-T pedestrian detection under partial overlap and sensor failure, showing that real-world fusion systems cannot always assume that both modalities are fully available and spatially complete \cite{rathinam_hybrid_2024}.

Tian et al. studied extreme modality imbalance in RGB-T detection and used modality pseudo-degradation during training to improve robustness when one modality becomes degraded \cite{tian_learning_2025}.

These works are closely related to the motivation of this study, but their goal is to design new fusion mechanisms.
This paper however keeps the detector architecture fixed and evaluates whether visible-branch robust training and blackout-aware training improve the robustness of existing RGB-only and RGB-T detectors.
This makes the contribution primarily empirical.
Visible-branch degradation is isolated on LLVIP and a comparison of clean, robustly trained, thermal-only, and RGB-T models under the same controlled evaluation protocol is done.

\section{Dataset and Baselines}
\label{sec:dataset_and_baselines}
This study builds on the TFDet codebase, which extends YOLOv5 for paired visible-thermal pedestrian detection.
This section summarizes the LLVIP dataset, the data preparation used in the codebase, and the detector baselines evaluated in this work.
The visible-branch corruption protocol is described separately in Section~\ref{sec:method_visible_degradation}.

\subsection{LLVIP Dataset}
All experiments were conducted on the LLVIP RGB-T pedestrian dataset.
LLVIP consists of aligned visible and long-wave infrared (LWIR) image pairs with matching filenames across modalities.
The dataset contains 15,488 paired samples in total, with 12,025 training pairs and 3,463 test pairs.
No custom resplitting was performed, and the official test split was used for all evaluation.
The task is single-class pedestrian detection, i.e., the only category is \textit{person}.
Because the two modalities are aligned, the same pedestrian annotations are reused across visible-only, thermal-only, and RGB-T settings.

\subsection{Detection Task and Data Preparation}
The repository converts the original COCO-style annotations into standard YOLO labels with box coordinates normalized to $[0,1]$.
No offline resizing is performed during conversion.
Instead, all models use online YOLOv5 letterbox resizing in the dataloaders and are trained and evaluated at $512\times512$, which keeps preprocessing consistent across RGB-only, thermal-only, and RGB-T experiments.
The final reported runs used 25 epochs, batch size 4, and two dataloader workers.

For RGB-T training, each visible image is paired with its thermal counterpart by filename, and the same label file supervises the visible, thermal, and fused inputs.
Although LLVIP thermal images are visually grayscale, they are loaded as three-channel arrays for compatibility with the YOLOv5 image pipeline.

\subsection{Baseline Models}
Three architectural baselines were considered: an RGB-only detector, a thermal-only detector, and an RGB-T fusion detector.
The RGB-only and thermal-only baselines both use YOLOv5l initialized from the pretrained checkpoint provided by Ultralytics, differing only in whether the visible or thermal modality is used as input.

The RGB-T baseline is the repository's TFDet-style fusion model, implemented as a YOLOv5l-derived architecture.
Relative to standard YOLOv5l, it introduces \texttt{TargetAwareFusion} blocks at the P3/8, P4/16, and P5/32 feature scales.
The model therefore retains the overall YOLOv5l detection pipeline while enabling cross-modal interaction between the visible and thermal branches.
As in the single-modality baselines, YOLOv5-compatible layers are initialized from the same checkpoint, whereas the fusion-specific parameters are learned during training.

Robust variants use the same architectures as their clean counterparts and differ only in the visible-branch training policy.
The final study therefore contains six trained models: RGB clean, RGB robust-shared, thermal clean, RGB-T clean, RGB-T robust-shared, and RGB-T robust-blackout.
The \textit{robust-shared} setting is the main fair comparison between RGB-only and RGB-T robustness, whereas \textit{robust-blackout} is an additional RGB-T-specific condition for visible-branch dropout.

\section{Visible-Branch Degradation and Robust Training}
\label{sec:method_visible_degradation}

\subsection{Robustness Study Formulation}
\label{subsec:robustness_formulation}
The objective of this study is to quantify how much pedestrian-detection performance depends on the quality of the visible branch and whether targeted robust training can reduce this dependence. 
Let $x^{v}$ denote the visible image, $x^{t}$ the thermal image, and $y$ the pedestrian annotations. 
For RGB-only detection, the model receives $(x^{v}, y)$. 
For RGB-T detection, it receives $(x^{v}, x^{t}, y)$.
An appearance-only visible degradation operator $D_{f,s}$ is defined, where $f$ is a degradation family and $s \in \{1,2,3\}$ is a severity level. 

During corrupted training or evaluation, the visible image is replaced by

\begin{equation}
    \tilde{x}^{v} = D_{f,s}(x^{v}),
\end{equation}

while the thermal image $x^{t}$, the image geometry, and all bounding-box annotations remain unchanged.

This isolates visible-branch robustness from other factors.
The study therefore asks how well RGB-only and RGB-T detectors preserve pedestrian-detection performance when the visible modality becomes unreliable while the thermal modality remains intact.
The implementation is intentionally branch-specific, as only the visible stream is corrupted, because the goal is not to simulate generic multi-modal failure, but to analyze sensitivity to visible-camera degradation under low-light conditions.

\subsection{Design Principles of the Degradation Protocol}
\label{subsec:design_principles}
The degradation protocol was designed around four constraints. 
First, all corruptions are appearance-only. 
They change pixel intensities and local texture, but never resize, crop, translate, or warp the image. 
In the training pipeline, the visible corruption is applied only after any shared geometric processing, so the degraded visible image remains spatially aligned with its labels and, for RGB-T models, with the thermal counterpart. 
Second, the corruptions are low-light relevant rather than decorative.
LLVIP already contains nighttime surveillance imagery, so the objective is not to create extreme synthetic effects, but to introduce realistic additional stressors that further weaken the visible branch. 
Third, the protocol supports both stochastic training-time augmentation and deterministic evaluation. 
Training should expose the model to a broad corruption distribution, whereas evaluation should test one precisely defined corruption condition at a time. 
Fourth, clean samples must remain part of the training distribution so that robustness is not gained at the expense of unnecessary clean-domain mismatch.

These design choices are important for scientific interpretation. 
Because labels and spatial alignment are preserved, performance changes can be attributed to degraded visible appearance rather than annotation drift or modality misregistration. 
Likewise, because the thermal branch is untouched, any residual robustness of the RGB-T detector can be interpreted as a consequence of cross-modal complementarity rather than simultaneous degradation of both inputs.

\subsection{Visible-Branch Degradation Families}
\label{subsec:degradation_families}
Four visible-branch degradation families are considered in this work.
Unless noted otherwise, each operator acts on a normalized visible image $x^{v} \in [0,1]^{H \times W \times 3}$, clips the result to $[0,1]$, preserves image size and bounding-box geometry, and leaves the thermal branch unchanged.

\begin{figure*}[t]
    \centering
    \includegraphics[width=\textwidth]{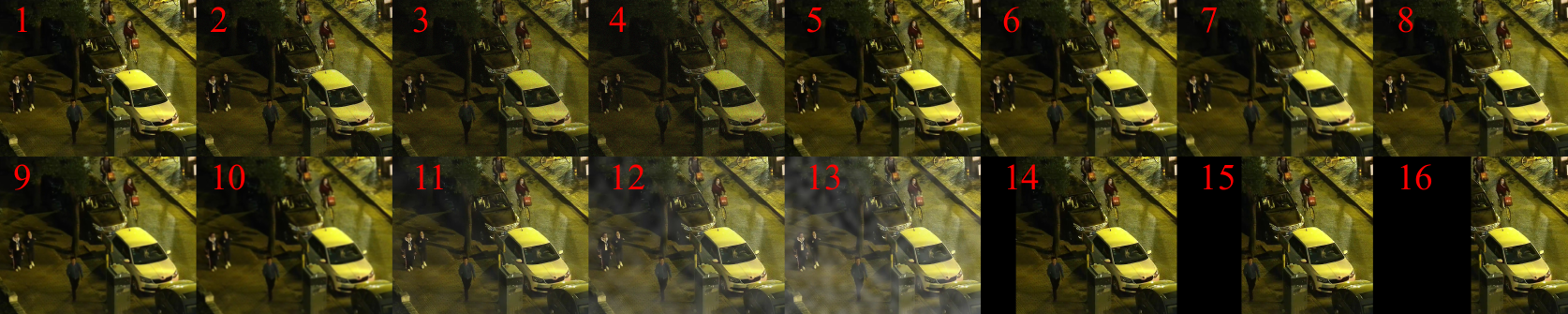}
    \caption{Overview of all degradation families and severities on one image from the LLVIP dataset. The first image in the upper left image is the clean baseline image. Images 2 to 4 show the low-light sensor noise degradation with severities 1, 2 and 3 respectively. Images 5 to 7 show the motion blur degradation with increasing severity. Images 8 to 10 show the defocus blur degradation with increasing severity. Images 11 to 13 depict the fog/haze-like degradation with increasing severity. Lastly, images 14, 15 and 16 show the blackout degradation with a blackout increasing from the left image border.}
    \label{fig:degradation_grid}
\end{figure*}

\subsubsection{Low-Light Sensor Noise}
\label{subsubsec:low_light_noise}
Low-light RGB degradation is modeled as mild underexposure followed by Poisson-Gaussian sensor noise:
\begin{equation}
    \begin{aligned}
        x^{v}_{1}
        &= \operatorname{clip}\!\left(
        \mu_s + c_s(e_s x^{v} - \mu_s), 0, 1
        \right), \\
        \tilde{x}^{v}
        &= \operatorname{clip}\!\left(
        \frac{1}{g_s}\operatorname{Poisson}(g_s x^{v}_{1}) + \eta,
        0, 1
        \right), \\
        \eta
        &\sim \mathcal{N}(0,\sigma_s^2).
    \end{aligned}
    \label{eq:lowlight_noise}
\end{equation}
with $\mu_{s} = \mathrm{mean}(e_{s}x^{v})$.
For severities $s=1,2,3$, the parameter tuples $(e_{s}, c_{s}, g_{s}, \sigma_{s})$ are $(0.92, 0.97, 60, 0.004)$, $(0.84, 0.92, 32, 0.008)$, and $(0.75, 0.86, 18, 0.014)$.
Thus, severity increases both underexposure and signal-dependent noise while retaining visually plausible low-light content.

\subsubsection{Blur}
\label{subsubsec:blur}
The blur family applies geometry-preserving convolution and is instantiated as either motion blur or defocus blur.
Motion blur uses a normalized line kernel with severity-dependent size $k_{s} \in \{5, 9, 13\}$ rotated by a random angle $\theta \sim \mathcal{U}(0, 180^{\circ})$.
Defocus blur uses a normalized disk kernel with radius $r_{s} \in \{2, 4, 6\}$ followed by Gaussian smoothing with $\sigma_{s} \in \{0.4, 0.9, 1.4\}$.
During training, the blur family is sampled first and then instantiated uniformly as motion or defocus blur.
This covers both directional smear and isotropic edge softening while progressively weakening pedestrian contours.

\subsubsection{Fog / Haze-Like Contrast Veiling}
\label{subsubsec:haze}
The haze operator uses a smooth transmission-airlight model,
\begin{equation}
    \tilde{x}^{v} = x^{v} \odot t_{s} + a_{s}(1 - t_{s}),
    \qquad
    t_{s} = \mathrm{clip}(1 - \alpha_{s} h_{s}, 0.45, 1),
\end{equation}
where the haze field is $h_{s} = 0.6\,b_{s} + 0.4\,v$ with low-frequency random base $b_{s}$ and vertical ramp $v$.
The random base is sampled on coarse grids of approximately $(H/72, W/72)$, $(H/56, W/56)$, and $(H/40, W/40)$ for $s=1,2,3$, then upsampled and Gaussian-smoothed with $\sigma=\{7,11,15\}$.
The haze parameters are $\alpha_{s} \in \{0.18, 0.30, 0.42\}$ and $a_{s} \in \{0.72, 0.80, 0.88\}$.
This produces a deterministic, low-cost contrast veil that suppresses edge and dark-region visibility.

\subsubsection{Visible-Branch Blackout}
\label{subsubsec:blackout}
Blackout multiplies the visible image by a binary mask that zeros a structured left, right, top, bottom, or border region.
For severities $s=1,2,3$, side masks remove $\rho_{s} \in \{0.18, 0.33, 0.50\}$ of the image width or height, and border masks remove $\beta_{s} \in \{0.06, 0.12, 0.20\}$ on each side.
A separate full-blackout stress case sets the entire visible image to zero.
Because this corruption can fully hide a labeled pedestrian in RGB while leaving the thermal image intact, it is excluded from the shared RGB-only robust regime and used only for RGB-T-specific training or evaluation.

\subsection{Severity Levels and Sampling Strategy}
\label{subsec:severity_sampling}
Each degradation family is defined at three discrete severity levels: mild ($s=1$), medium ($s=2$), and severe ($s=3$). 
The severity ladder is monotonic by construction. 
For noise, higher severity means lower effective exposure and stronger Poisson-Gaussian noise. 
For blur, higher severity means wider blur support and stronger contour degradation. 
For haze, higher severity means greater contrast veiling. 
For blackout, higher severity masks a larger fraction of the visible image.

During robust training, severity is sampled stochastically with a distribution biased toward mild and medium corruption. 
Specifically, the probabilities are $0.50$, $0.35$, and $0.15$ for severities 1, 2, and 3, respectively.
This bias reflects the expectation that moderate visible degradation is more common than catastrophic failure, while still exposing the model to severe cases often enough to shape its decision boundary. 
The corruption family is sampled independently according to the regime-specific probabilities listed in Table~\ref{tab:visible_degradation_training_regimes}. 
Because the clean case is part of the same sampling space, not every training image is degraded. Instead, each mini-batch naturally contains a mixture of clean and corrupted visible inputs, which helps preserve nominal-domain performance while promoting visible-branch robustness.

\begin{table}[h]
    \caption{Training-time sampling probabilities for visible-branch degradation families. Probabilities sum to one within each regime. The shared regime is used for both RGB-only and RGB-T robust training to allow a comparison without visible blackout.}
    \label{tab:visible_degradation_training_regimes}
    \centering
    \renewcommand{\arraystretch}{1.15}
    \begin{tabular}{lccccc}
        \hline
        \textbf{Training regime} & \textbf{Clean} & \textbf{Noise} & \textbf{Blur} & \textbf{Haze} & \textbf{Blackout} \\
        \hline
        RGB robust-shared & 0.40 & 0.24 & 0.22 & 0.14 & 0.00 \\
        RGB-T robust-shared & 0.40 & 0.24 & 0.22 & 0.14 & 0.00 \\
        RGB-T robust-blackout & 0.30 & 0.22 & 0.20 & 0.16 & 0.12 \\
        \hline
    \end{tabular}
\end{table}

Figure~\ref{fig:degradation_grid} visualizes the four degradation families with the three severity degrees on a sample image from the LLVIP dataset.

\subsection{Robust Training Variants}
\label{subsec:robust_training_variants}
Three robust-training regimes are considered. The first is \emph{RGB robust-shared}, which is applied to the RGB-only detector. 
The second is \emph{RGB-T robust-shared}, which applies the same family probabilities to the RGB-T detector. 
These two regimes use an identical visible corruption distribution and intentionally exclude blackout. 
This shared design yields a fair comparison between RGB-only and RGB-T robust training because both models are exposed to the same visible perturbation families and severity distribution.

The third regime is \emph{RGB-T robust-blackout}. 
It extends the RGB-T training distribution by assigning a non-zero probability to visible blackout while correspondingly reducing the clean-sample probability. 
This is done because in a fusion model, a partially unavailable visible stream is still meaningful because the thermal branch remains informative and can potentially compensate for missing RGB evidence. 
In contrast, the same corruption would be problematic for RGB-only training, where a fully or mostly hidden pedestrian could remain labeled despite being unobservable in the input, forcing the model to learn information where none is available.

\subsection{Deterministic Corruption Protocol for Evaluation}
\label{subsec:deterministic_evaluation}
The evaluation protocol differs from the training protocol. 
During validation, corruption is not sampled from a mixture. 
Instead, one degradation family and one severity level are fixed for the entire run. 
For the blur family, the evaluation condition is fixed further as either defocus blur or motion blur. 
As a result, every validation image in that run is evaluated under the same corruption condition. 
This produces condition-specific measurements such as ``noise severity 2'' or ``motion blur severity 3,'' which are directly comparable across models.

To ensure reproducibility, evaluation corruptions are deterministic. 
Given a fixed degradation configuration and seed, each validation image receives the same corruption every time it is processed. 
The deterministic protocol therefore isolates model behavior under a controlled corruption condition and supports exact re-evaluation of the same robustness setting. 
In summary, training uses stochastic mixed corruption to shape robustness, whereas evaluation uses fixed deterministic corruption to measure it cleanly and transparently.

\section{Experiments and Results}
\label{sec:experiments_and_results}

\subsection{Experimental Setup}
Six trained models were evaluated in this study: RGB clean, RGB robust-shared, thermal clean, RGB-T clean, RGB-T robust-shared, and RGB-T robust-blackout.
The RGB-only and thermal-only detectors use the YOLOv5l architecture, whereas the fusion detector uses the TFDet RGB-T variant introduced earlier in the paper.
The comparison between clean, robust-shared, and robust-blackout training can be interpreted as an ablation over the proposed visible-branch robustness design.

All reported scores were obtained from the best checkpoint of each 25-epoch training run with input resolution $512 \times 512$, batch size 4, and two dataloader workers.
No hyperparameter tuning was performed due to computational and time constraints. 
Instead, all models were trained with the same fixed YOLOv5/TFDet configuration, so that performance differences can be attributed primarily to modality choice and visible-branch robust training rather than to model-specific tuning.
Validation was performed on the LLVIP test split, which contains 3,463 paired samples and 7,931 pedestrian instances.

Clean validation was run on the unmodified evaluation split for all trained models.
Corrupted validation was then performed with the deterministic protocol from Section~\ref{sec:method_visible_degradation}, such that one degradation family and one severity level were fixed for each run.
For RGB-only and RGB-T models, separate validation runs were conducted for low-light noise, defocus blur, motion blur, and fog at severities 1 to 3.
For RGB-T models, additional validation runs were conducted for visible-branch blackout at severities 1 to 3.
The thermal-only model was evaluated once on clean data and is used as an unchanged reference, since the visible-branch corruption protocol does not affect its input modality.

The primary reported metrics are precision, recall, mAP$_{0.5}$, and mAP$_{0.5:0.95}$. Precision and recall quantify the correctness and completeness of detections, respectively. 
mAP$_{0.5}$ measures detection performance at an IoU threshold of 0.5, while mAP$_{0.5:0.95}$ averages performance across increasingly strict IoU thresholds and therefore places greater emphasis on accurate object localization.
To summarize corrupted-domain behavior, family-wise means were computed across the corresponding corrupted validation runs.
For blur, the reported family means average across both defocus and motion blur as well as all three severities.
All tables and plots in this section are derived from the deterministic validation outputs stored in the validation summary CSV.

\subsection{Clean Validation Performance}

\begin{table*}[!t]
    \centering
    \normalsize
    \setlength{\tabcolsep}{11pt}
    \renewcommand{\arraystretch}{1.18}
    \caption{Clean validation performance on the LLVIP benchmark. Best values in each metric column are shown in bold.}
    \label{tab:clean_validation_performance}
        \begin{tabular*}{\textwidth}{@{\extracolsep{\fill}}lcccc@{}}
        \hline\hline
        Model & Precision & Recall & mAP$_{0.5}$ & mAP$_{0.5:0.95}$ \\
        \hline
        RGB clean & 0.919 & 0.852 & 0.914 & 0.538 \\
        RGB robust-shared & 0.926 & 0.871 & 0.920 & 0.541 \\
        Thermal clean & \textbf{0.964} & 0.917 & 0.970 & 0.675 \\
        RGB-T clean & 0.959 & \textbf{0.925} & 0.973 & 0.670 \\
        RGB-T robust-shared & 0.962 & 0.922 & \textbf{0.975} & 0.680 \\
        RGB-T robust-blackout & 0.959 & 0.922 & 0.973 & \textbf{0.681} \\
        \hline
    \end{tabular*}
\end{table*}

Table~\ref{tab:clean_validation_performance} summarizes the clean-domain validation results.
The RGB-only baseline is clearly the weakest model on clean LLVIP, reaching 0.914 mAP$_{0.5}$ and 0.538 mAP$_{0.5:0.95}$.
Applying the shared robust-training regime to the RGB-only detector does not introduce a clean-domain penalty.
Instead, the RGB robust-shared model improves slightly to 0.920 mAP$_{0.5}$ and 0.541 mAP$_{0.5:0.95}$.

The thermal-only baseline is already much stronger than the RGB-only baseline, achieving 0.970 mAP$_{0.5}$ and 0.675 mAP$_{0.5:0.95}$.
This confirms that the thermal modality provides highly reliable pedestrian evidence in the low-light LLVIP setting.
The RGB-T fusion models perform at least as well as the thermal-only baseline and achieve the best overall clean results.
Among them, RGB-T robust-shared attains the highest mAP$_{0.5}$ at 0.975, while RGB-T robust-blackout attains the highest mAP$_{0.5:0.95}$ at 0.681.

These clean-domain results establish two immediate observations.
First, fusion provides a large improvement over RGB-only detection on LLVIP.
Second, the proposed robust-training variants do not harm validation performance and instead remain competitive with, or slightly better than, their clean counterparts.

\subsection{Robustness Under Visible-Branch Corruptions}

\begin{table*}[!t]
\centering
\normalsize
\setlength{\tabcolsep}{8pt}
\renewcommand{\arraystretch}{1.18}
\caption{Mean corrupted validation performance on LLVIP. The family columns report mean mAP$_{0.5}$ over all corrupted validation runs in the respective degradation family. The last two columns report the overall mean corrupted mAP$_{0.5}$ and mAP$_{0.5:0.95}$ across all corrupted conditions. For the thermal-only model, corrupted columns equal clean performance because the visible-only corruptions do not affect the thermal input. Best values in each metric column are shown in bold.}
\label{tab:mean_corrupted_performance}
\begin{tabular*}{\textwidth}{@{\extracolsep{\fill}}lcccccc@{}}
\hline\hline
Model & Noise & Blur & Fog & Blackout & Mean corr. mAP$_{0.5}$ & Mean corr. mAP$_{0.5:0.95}$ \\
\hline
RGB clean & 0.619 & 0.722 & 0.879 & -- & 0.735 & 0.384 \\
RGB robust-shared & 0.884 & 0.880 & 0.917 & -- & 0.890 & 0.505 \\
Thermal clean & 0.970 & 0.970 & 0.970 & 0.970 & 0.970 & 0.675 \\
RGB-T clean & 0.973 & 0.972 & 0.972 & 0.972 & 0.972 & 0.662 \\
RGB-T robust-shared & \textbf{0.974} & \textbf{0.974} & \textbf{0.974} & \textbf{0.974} & \textbf{0.974} & 0.677 \\
RGB-T robust-blackout & 0.973 & 0.973 & 0.972 & 0.972 & 0.973 & \textbf{0.680} \\
\hline
\end{tabular*}
\end{table*}

\begin{figure*}[!t]
    \centering
    \includegraphics[width=\textwidth]{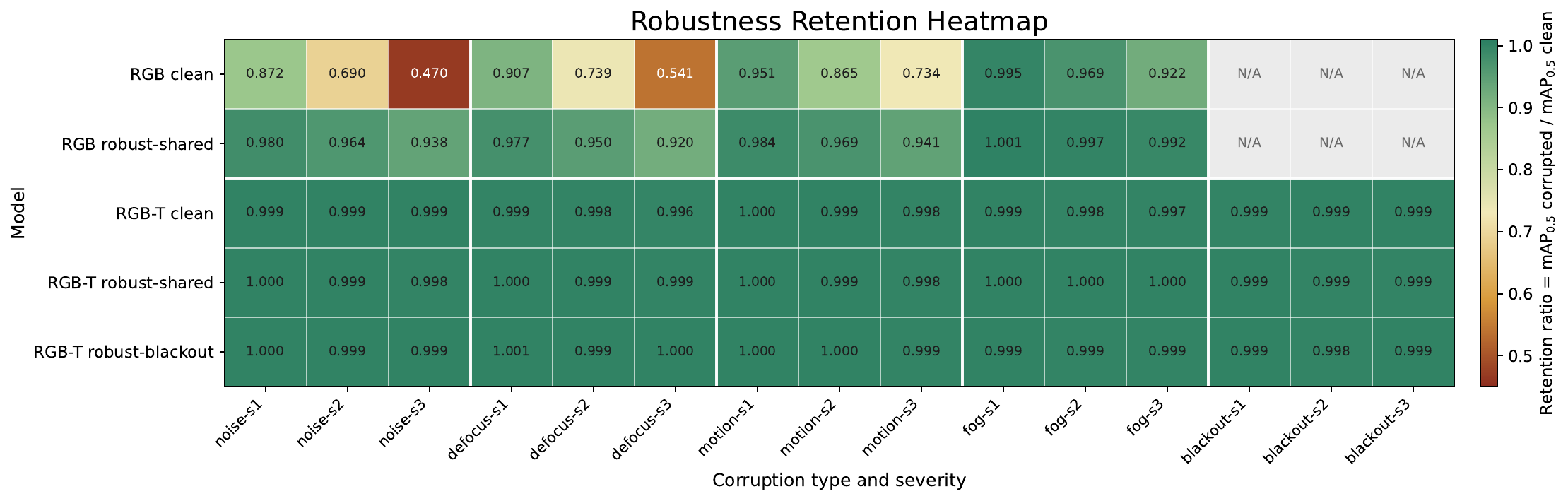}
    \caption{Robustness-retention heatmap based on mAP$_{0.5}$ corrupted divided by mAP$_{0.5}$ clean. Higher values indicate that more clean-domain performance is retained under visible-branch corruption.}
    \label{fig:robustness_retention_heatmap}
\end{figure*}

\begin{figure*}[!t]
    \centering
    \includegraphics[width=\textwidth]{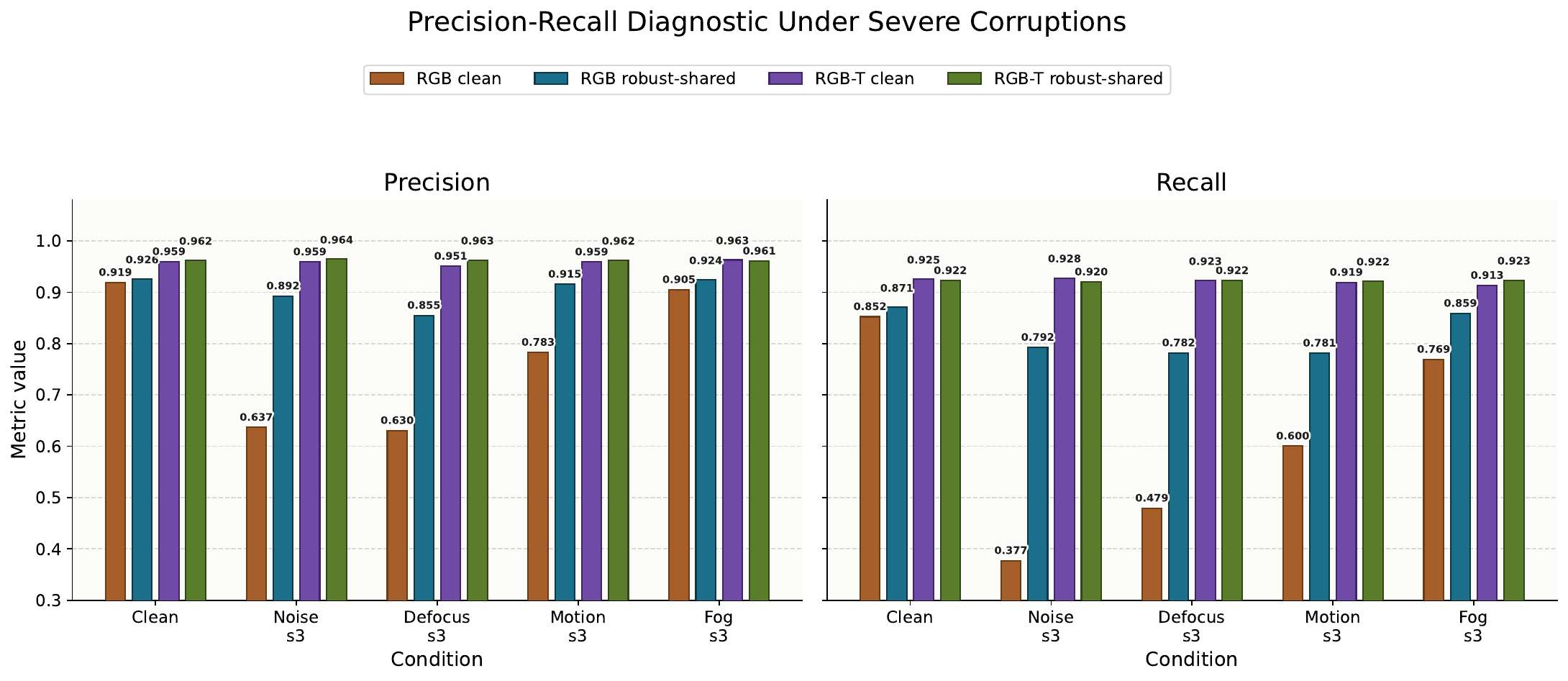}
    \caption{Precision and recall under clean input and under severity-3 visible corruptions for selected RGB-only and RGB-T models.}
    \label{fig:precision_recall_diagnostic}
\end{figure*}

The main corrupted-domain results are reported in Table~\ref{tab:mean_corrupted_performance}, while Fig.~\ref{fig:robustness_retention_heatmap} visualizes the corresponding retention ratios.
The dominant pattern is a strong modality-dependent robustness gap.
The RGB clean model shows a marked performance collapse once the visible input is degraded, whereas all RGB-T models remain highly stable.
Across all corrupted conditions, the mean corrupted mAP$_{0.5}$ of RGB clean drops to 0.735, compared with 0.972 for RGB-T clean, 0.974 for RGB-T robust-shared, and 0.973 for RGB-T robust-blackout.

This gap is most pronounced for low-light noise and blur.
For RGB clean, the retention ratio falls to 0.470 under low-light noise severity 3 and to 0.541 under defocus blur severity 3.
The corresponding corrupted mAP$_{0.5}$ values are only 0.429 and 0.495, respectively.
In contrast, the RGB-T models retain approximately their full clean-domain performance across the same conditions, with retention values remaining essentially at 1.0 throughout the heatmap.

Fog causes a smaller degradation than noise or blur for the RGB-only baseline, but the same qualitative pattern remains.
The RGB clean model still declines from 0.914 mAP$_{0.5}$ on clean data to 0.843 under fog severity 3, whereas the RGB-T models remain near their clean-domain operating point.
The thermal-only model, which is unaffected by visible-branch corruption by construction, serves as a stable reference at 0.970 mAP$_{0.5}$ and 0.675 .
The fact that the RGB-T models remain close to this reference indicates that the fusion detector is able to rely strongly on thermal information when the visible branch becomes unreliable.

Figure~\ref{fig:precision_recall_diagnostic} further shows how this degradation manifests in detection behavior.
For RGB clean, severe corruption primarily induces a recall collapse, which indicates many missed pedestrians.
Under low-light noise severity 3, recall falls from 0.852 on clean input to 0.377, while precision falls from 0.919 to 0.637.
A similar pattern appears under defocus blur severity 3, where recall drops to 0.479.
By contrast, the RGB-T models keep both precision and recall near their clean values across the same severe conditions.

\subsection{Effect of Shared Robust Training}

\begin{table*}[!t]
\centering
\normalsize
\setlength{\tabcolsep}{8pt}
\renewcommand{\arraystretch}{1.18}
\caption{Robustness gain in mAP$_{0.5}$ relative to the corresponding clean model. Each family entry reports the mean gain over severities~1--3. The blur column reports the mean gain averaged over defocus and motion blur conditions. The mean gain column averages the reported family gains in the same row. Best values in each metric column are shown in bold.}
\label{tab:robustness_gain}
\begin{tabular*}{\textwidth}{@{\extracolsep{\fill}}lccccc@{}}
\hline\hline
Comparison & Noise & Blur & Fog & Blackout & Mean gain \\
\hline
RGB robust-shared - RGB clean & \textbf{0.2645} & \textbf{0.1584} & \textbf{0.0375} & -- & \textbf{0.1535} \\
RGB-T robust-shared - RGB-T clean & 0.0013 & 0.0020 & 0.0029 & \textbf{0.0013} & 0.0019 \\
RGB-T robust-blackout - RGB-T clean & 0.0003 & 0.0013 & 0.0008 & -0.0003 & 0.0005 \\
\hline
\end{tabular*}
\end{table*}

\begin{figure}[!t]
    \centering
    \includegraphics[width=\columnwidth]{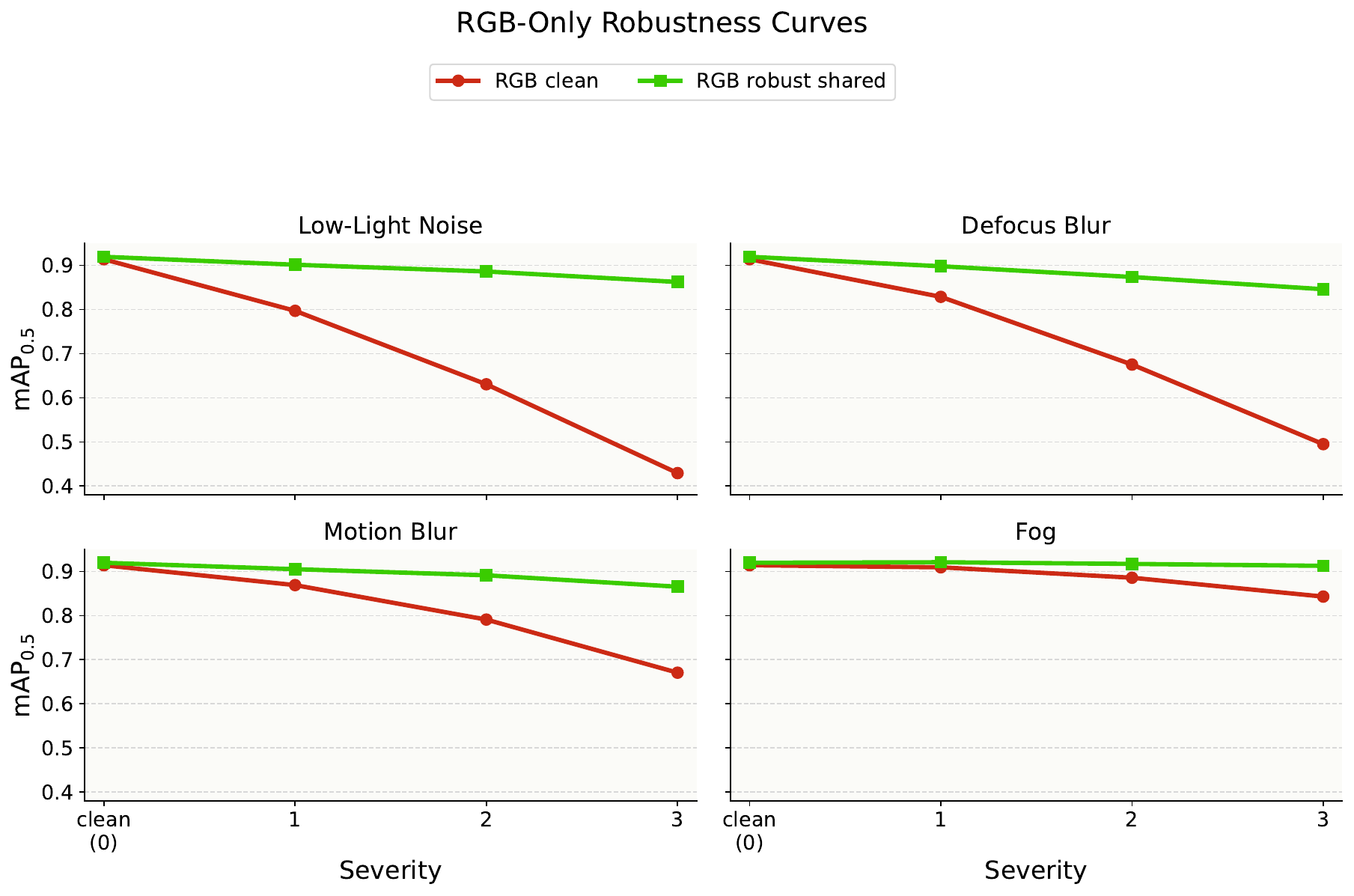}
    \caption{RGB-only robustness curves for the clean and robust-shared models across visible-corruption families and severities. Clean baseline at severity 0; robust training should flatten the degradation-induced drop.}
    \label{fig:rgb_only_robustness_curves}
\end{figure}

Table~\ref{tab:robustness_gain} and Fig.~\ref{fig:rgb_only_robustness_curves} show that shared robust training is highly effective for the RGB-only detector.
Relative to RGB clean, the RGB robust-shared model gains 0.265 mean mAP$_{0.5}$ under low-light noise, 0.158 under blur, and 0.038 under fog.
Its overall mean corrupted mAP$_{0.5}$ gain is 0.154.
These improvements are large in absolute terms and are consistent across all RGB-visible corruption families.

The severity curves show that this gain is not limited to mild corruption.
Under low-light noise severity 3, RGB clean reaches only 0.429 mAP$_{0.5}$, whereas RGB robust-shared reaches 0.863.
Under defocus blur severity 3, the corresponding scores are 0.495 and 0.846.
Under motion blur severity 3, they are 0.670 and 0.865.
Even under fog severity 3, where the clean RGB model is more stable than under noise or blur, robust training still improves mAP$_{0.5}$ from 0.843 to 0.913.

The same shared robust-training policy yields only marginal gains for RGB-T fusion.
Relative to RGB-T clean, RGB-T robust-shared improves the mean corrupted mAP$_{0.5}$ by only 0.0019 overall, with family-wise gains between 0.0013 and 0.0029.
This indicates that the clean RGB-T model is already highly robust to visible-branch corruption in the LLVIP setting.
As a result, shared robust training substantially benefits the RGB-only detector but changes RGB-T performance only at the third decimal place.

\enlargethispage{2\baselineskip}
\subsection{Effect of Visible-Branch Blackout Training}
\begin{figure*}[!t]
    \centering
    \includegraphics[width=\textwidth]{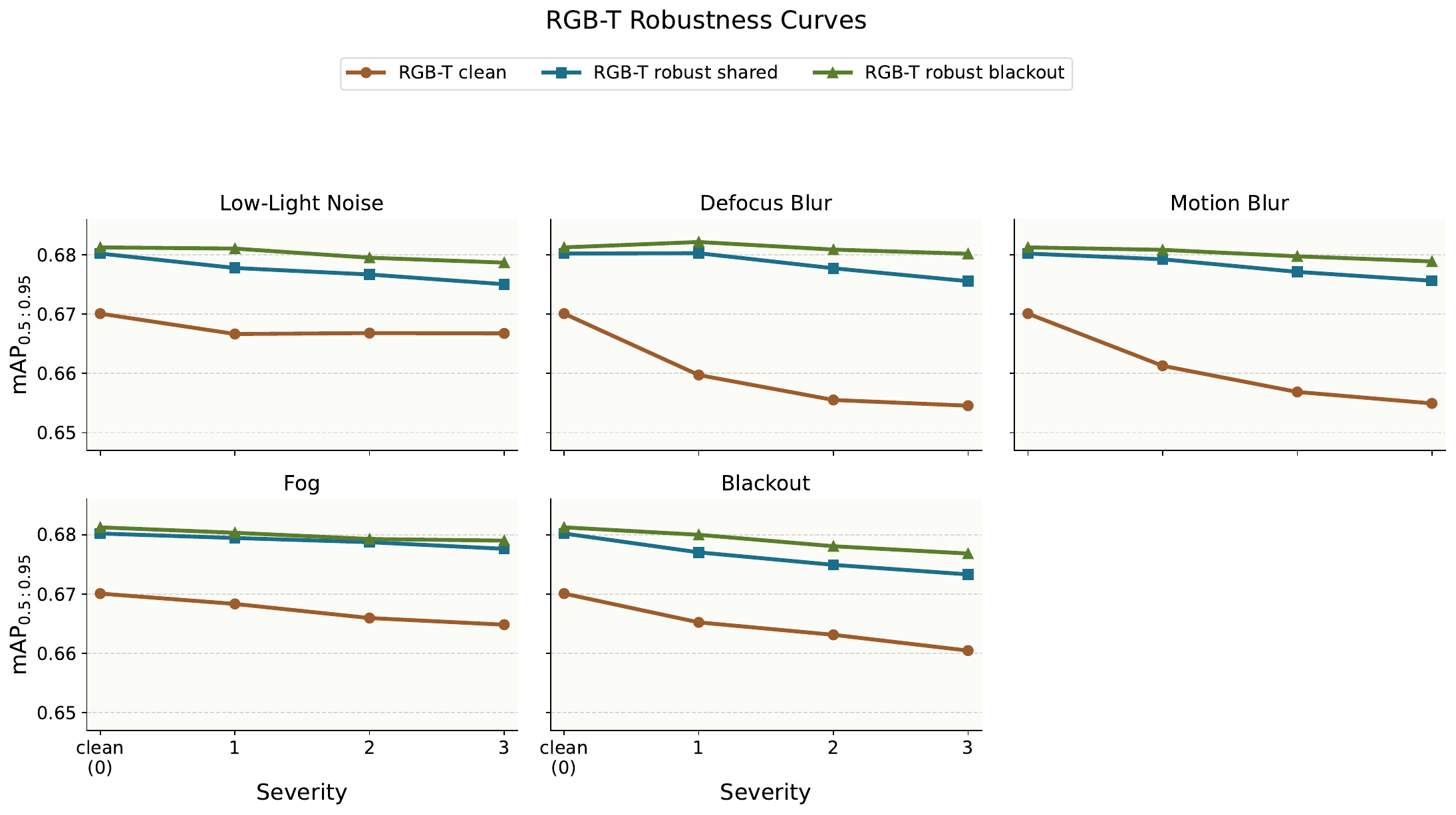}
    \caption{RGB-T robustness curves for the clean, robust-shared, and robust-blackout models across visible-corruption families and severities. Clean baseline at severity 0; robust RGB-T training should limit the degradation-induced localization drop.}
    \label{fig:rgbt_robustness_curves}
\end{figure*}

Figure~\ref{fig:rgbt_robustness_curves} isolates the three RGB-T variants and shows that explicit blackout-aware training produces only a small additional effect beyond the already strong fusion baseline.
On mAP$_{0.5}$, RGB-T robust-blackout does not provide a meaningful gain over RGB-T clean.
Its mean corrupted mAP$_{0.5}$ gain relative to RGB-T clean is only 0.0005 overall, and the dedicated blackout-family gain is slightly negative at the mAP$_{0.5}$ level.
Thus, blackout-aware training does not materially change whether pedestrians are detected under the loose IoU threshold of 0.5.

The effect is clearer when considering the stricter mAP$_{0.5:0.95}$ metric.
Among all RGB-T variants, RGB-T robust-blackout achieves the best clean-domain  at 0.681 and the best mean corrupted  at 0.680.
On the dedicated blackout curves, it also remains consistently above RGB-T clean across severities 1 to 3.
This suggests that blackout-aware training mainly improves localization quality under partial visible-branch dropout rather than broad detection performance.

The comparison with RGB-T robust-shared is also informative.
Shared robust training already captures most of the available improvement for RGB-T fusion under visible corruption.
Adding explicit blackout exposure changes the results only slightly, but the change is directionally favorable on the stricter localization metric.

\section{Discussion}
\label{sec:discussion}

\subsection{Interpretation of the Main Findings}
The main answer to the research question is that RGB-T detection remains substantially more stable than RGB-only detection when the visible branch becomes unreliable under the tested LLVIP conditions.
As shown in Table~\ref{tab:mean_corrupted_performance} and Fig.~\ref{fig:robustness_retention_heatmap}, the RGB-only baseline is strongly affected by visible-branch degradation, with the largest losses under low-light noise and blur.
By contrast, the RGB-T models stay close to their clean-domain operating point across the same corruption families and severities.

This pattern is consistent with the sensing properties of the two modalities.
In LLVIP, the visible branch is the modality that degrades first, whereas the thermal branch continues to provide stable pedestrian evidence.
The results therefore suggest that, for this dataset, detector family, and corruption protocol, the thermal modality acts as the main robustness anchor when RGB quality deteriorates.
At the same time, the visible branch is not irrelevant, because the RGB-T models still slightly outperform the thermal-only baseline on clean data.
The correct interpretation is therefore not that RGB-T fusion is always robust in general, but that modality complementarity is highly effective when visible degradation is the dominant failure mode.

Figure~\ref{fig:precision_recall_diagnostic} further clarifies how visible corruption affects RGB-only detection.
Under severe noise and defocus blur, the strongest degradation occurs in recall rather than precision, indicating that the main failure mode is missed pedestrians rather than a large rise in false positives.
This is practically important because it means visible degradation primarily reduces detectable pedestrian evidence instead of merely confusing the detector with additional background responses.

\subsection{Effect of Robust Training}
The robust-training results are asymmetric across modalities.
Shared robust training yields large gains for RGB-only detection, as shown in Table~\ref{tab:robustness_gain} and Fig.~\ref{fig:rgb_only_robustness_curves}.
This is expected because the RGB-only detector depends entirely on the visible branch, so exposure to degraded visible inputs directly addresses its dominant vulnerability.
In this sense, corruption-aware training functions as a task-specific robustness regularizer for RGB-only detection.

The same training strategy produces only marginal gains for RGB-T fusion.
The most plausible interpretation is that the clean RGB-T baseline already solves most of the robustness problem through thermal fallback.
Once the visible branch degrades, the detector can still rely on the thermal modality, leaving limited headroom for shared robust training to improve coarse detection performance.
This does not imply that robust training is unimportant for fusion models in general.
Rather, it indicates that under the present experimental setting, modality complementarity is the stronger robustness mechanism.

The blackout results lead to a similarly nuanced conclusion.
Figure~\ref{fig:rgbt_robustness_curves} shows that explicit blackout-aware RGB-T training has little effect on coarse mAP$_{0.5}$, but a small benefit on the stricter localization metric mAP$_{0.5:0.95}$.
This suggests that structured visible dropout mainly affects localization refinement rather than the basic decision of whether a pedestrian is present.

\subsection{Implications and Limitations}
The study shows that clean validation alone is not sufficient for judging detector reliability in low-light RGB-T perception.
Family-specific corruption analysis reveals behavior that would remain hidden if robustness were reduced to a single clean-domain score.
It also shows that mAP should be interpreted together with precision and recall, because severe visible corruption in the RGB-only case is driven mainly by missed detections.

At the same time, the findings should be interpreted within the limits of the present study.
First, all experiments were conducted on LLVIP, whose low-light conditions favor strong thermal evidence.
Second, only one detector family was evaluated, namely YOLOv5l single-modality baselines and one TFDet-style RGB-T fusion model.
Third, the corruptions are synthetic but controlled and were designed to isolate visible-branch degradation rather than to exhaust all real-world failure modes.
Fourth, the thermal branch was intentionally kept clean throughout evaluation, so the paper addresses visible-branch robustness rather than joint multi-modal degradation.
Fifth, the experiments are based on one training configuration and effectively one realization per regime, without a multi-seed statistical analysis.

Taken together, these limitations mean that the present conclusions should be read as defensible evidence for the tested LLVIP setting, detector family, and corruption protocol, rather than as universal claims about RGB-T robustness.
Within that scope, however, the implications are clear.
For RGB-only perception, corruption-aware training is highly valuable because it directly reduces the dominant failure mode under degraded visible input.
For RGB-T perception, the stronger source of robustness is the thermal modality itself, while visible-branch robust training mainly provides incremental refinement.

\section{Conclusion and Outlook}
\label{sec:conclusion_and_outlook}

This paper investigated the research question of how robust RGB-T pedestrian detection remains when the visible modality becomes progressively unreliable.
A controlled visible-branch degradation protocol for noise, blur, haze-like contrast veiling, and blackout was introduced to isolate this problem under deterministic evaluation while preserving geometry, annotations, and RGB-thermal alignment.
The results show that RGB-T detection degrades much more gracefully than RGB-only detection under visible corruption, indicating that, for the tested LLVIP setting, detector family, and corruption protocol, the thermal modality acts as the main robustness anchor.
Shared corruption-aware training produced large gains for RGB-only detection but only marginal gains for RGB-T fusion, while blackout-aware training mainly affected the stricter localization metric mAP$_{0.5:0.95}$.
Overall, the study suggests that modality complementarity is the dominant source of robustness in this low-light RGB-T setting, whereas corruption-aware training is most valuable when the visible branch is the sole sensing modality.
These conclusions should be interpreted within the limits of one dataset, one detector family, synthetic but controlled visible degradations, and the absence of multi-seed statistical evaluation.
Future work should extend the analysis to additional RGB-T datasets and architectures, repeated multi-seed experiments, joint degradation of both modalities, and adaptive fusion mechanisms that respond explicitly to modality reliability.

\printbibliography

\end{document}